\documentclass[runningheads]{llncs}

\usepackage{accv}

\usepackage{accvabbrv}

\usepackage{graphicx}
\usepackage{booktabs}

\usepackage[accsupp]{axessibility}  

\newcommand{\bx}{\mathbf{x}}

\newcommand{\bz}{\mathbf{z}}

\newcommand{\nR}{\mathbb{R}}

\newcommand{\cD}{\mathcal{D}}

\newcommand{\figref}[1]{\Fig~\ref{#1}}
\newcommand{\secref}[1]{Section~\ref{#1}}

\newcommand{\tabref}[1]{Table~\ref{#1}}

\makeatletter
\DeclareRobustCommand\onedot{\futurelet\@let@token\@onedot}
\def\@onedot{\ifx\@let@token.\else.\null\fi\xspace}
\def\eg{e.g\onedot} 
\def\ie{i.e\onedot} 
 
 \def\vs{vs\onedot}

\def\Fig{Fig\onedot}   
\makeatother

\newcommand{\xdownarrow}[1]{%
  {\left\downarrow\vbox to #1{}\right.\kern-\nulldelimiterspace}
}

\newcommand{\xuparrow}[1]{%
  {\left\uparrow\vbox to #1{}\right.\kern-\nulldelimiterspace}
}

\newcommand{\boldparagraph}[1]{\vspace{0.15cm}\noindent{\bf #1.} }

\newcommand{\boldquestion}[1]{\vspace{0.2cm}\noindent{\bf #1} }

\definecolor{myred}{RGB}{178, 34, 34}
\definecolor{mygreen}{RGB}{34, 139, 34}
\definecolor{relacs}{RGB}{184, 84, 80}
\definecolor{internvl}{RGB}{22, 153, 213}
\definecolor{vista}{RGB}{59, 125, 35}

\usepackage[table]{xcolor}
\usepackage{multirow}
\usepackage{makecell}
\usepackage{bbding}

\usepackage{hyperref}

\usepackage{orcidlink}

\begin{document}

\title{Counterfactual Reward Learning \\for Autonomous Driving} 


\author{Eray Çakar\inst{1,2} \and
Shadi Hamdan\inst{1,2} \and
Jiazhi Yang\inst{4} \and
Tianyu Li\inst{3} \and
Hongyang Li\inst{3} \and
Fatma Güney\inst{1,2}
}

\authorrunning{E.~Çakar et al.}



\institute{Koç University \and
KUIS AI Center \\ \email{ecakar20@ku.edu.tr} \and
The University of Hong Kong \and
The Chinese University of Hong Kong \\
}

\maketitle

\begin{abstract}
Assessing the quality of driving behavior is a key capability for autonomous driving. Existing methods are typically designed in simulation and rely on privileged information, making them inapplicable to real-world driving videos. Recent work infers rewards from videos as a byproduct of video prediction, but such models often conflate inherent uncertainty with undesirable behavior. To ensure robustness across a wide range of driving behaviors, from expert maneuvers to traffic violations and collisions, we construct Counterfactual CARLA (COCA), a dataset of counterfactual driving scenarios in CARLA. Using COCA, we train a reward prediction model (RELACS) that scores driving behavior directly from visual observations without relying on privileged information or future prediction. Despite being trained on synthetic data, RELACS generalizes well to real-world driving scenarios and proves practically useful for data curation by effectively identifying high-quality subsets that preserve downstream driving performance. The code and dataset will be available at \href{https://github.com/eraycakar/relacs}{https://github.com/eraycakar/relacs}.
\end{abstract}
\section{Introduction}
\label{sec:intro}
Autonomous driving requires a reliable understanding of whether a sequence of actions reflects good or bad driving, a notion commonly captured as a reward function. Such a signal plays a central role not only in providing feedback for policy learning but also in data-centric pipelines: selecting high-quality demonstrations for training, identifying valuable corner cases for testing, and filtering or ranking generated rollouts from physical simulations or world models. As driving datasets grow dramatically in scale and diversity, a scalable and generalizable measure of driving quality becomes essential.

However, reward functions in driving are typically designed in simulation and rely on privileged information, such as precise lane geometry or collision indicators, making them unsuitable for real-world cases where such information is unavailable or noisy.
Our goal is to learn a reward model that can assess driving quality directly from videos, operating effectively both in simulation and in real-world driving scenarios.

\begin{figure}[t]
    \centering
    \begin{subfigure}{0.40\textwidth}
        \centering
        \includegraphics[width=\linewidth]{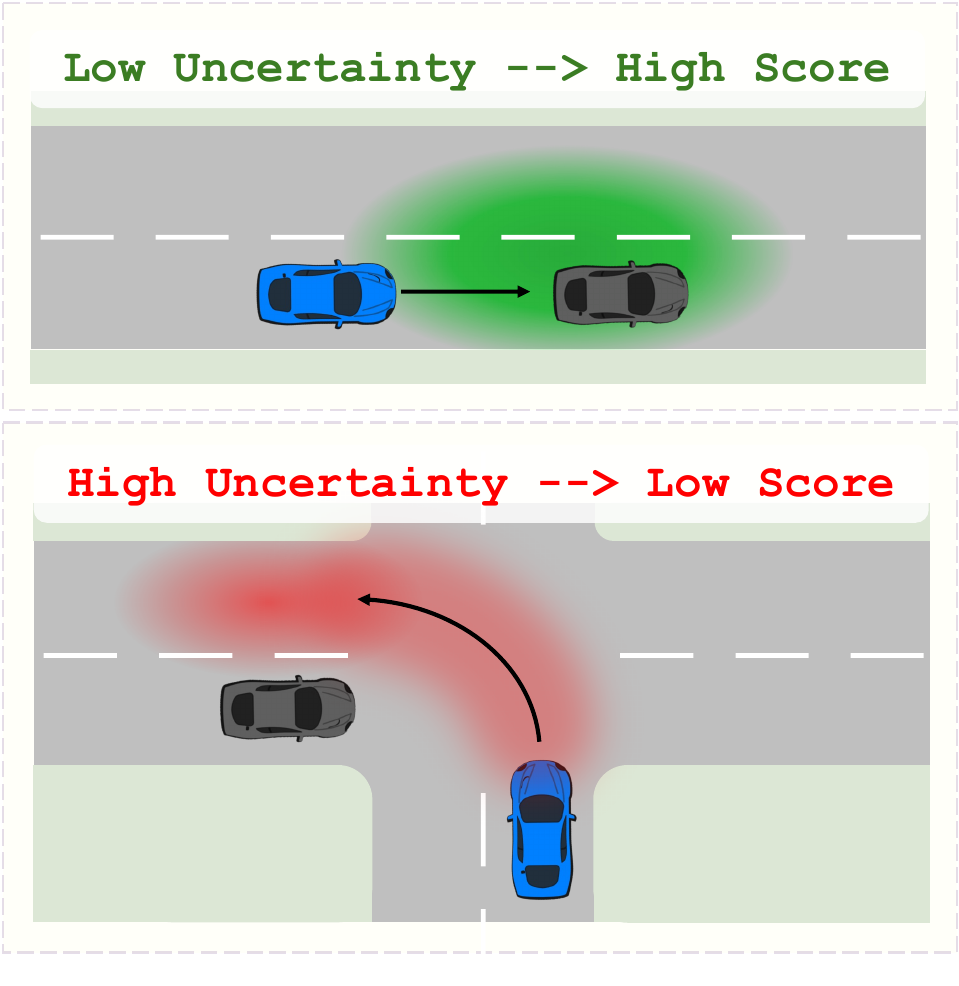}
        \caption{Likelihood-based}
        \label{fig:teaser_a}
    \end{subfigure}
    \hspace{10pt}
    \begin{subfigure}{0.40\textwidth}
        \centering
        \includegraphics[width=\linewidth]{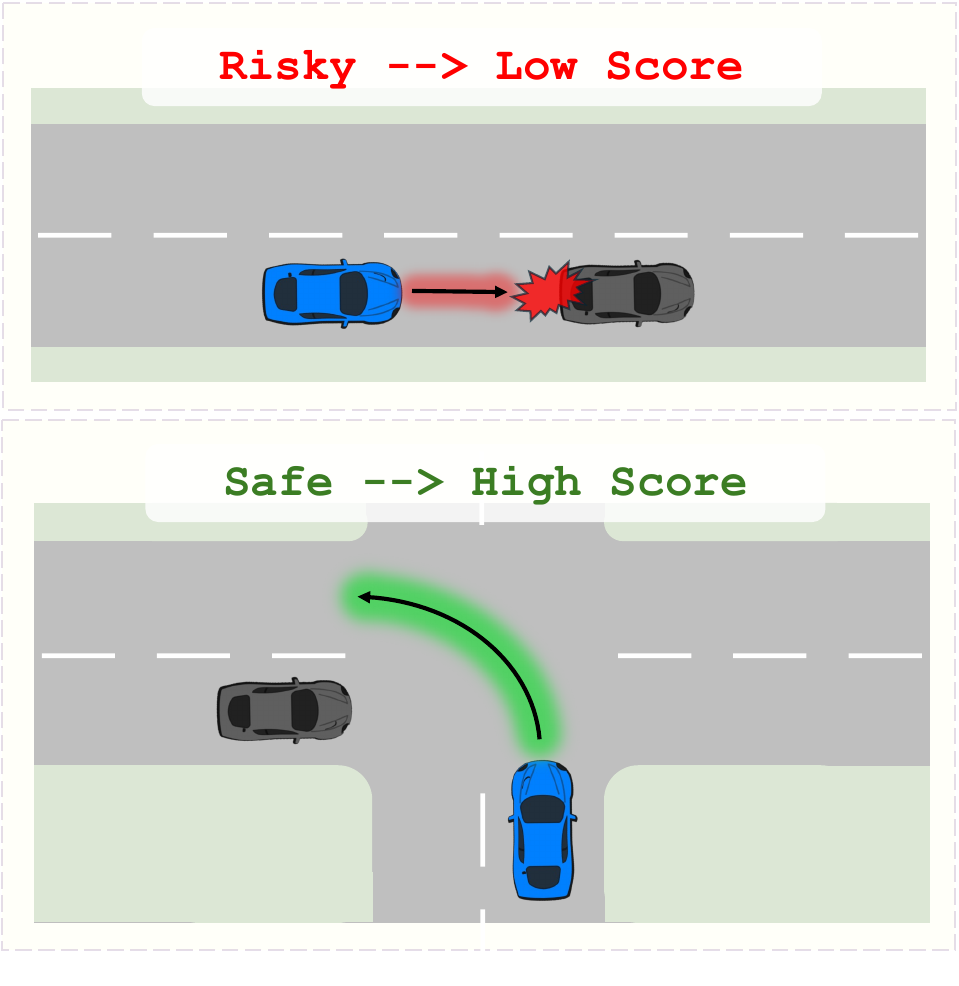}
        \caption{RELACS}
        \label{fig:teaser_b}
    \end{subfigure}
    \caption{\textbf{Problem with Likelihood-based Reward.} \textbf{(a)} Reward functions based on future predictions by a video prediction model may score uncertain but safe scenarios, \eg, a turn (\textbf{bottom}), lower than unsafe ones like crashes (\textbf{top}). 
    \textbf{(b)} We propose a dedicated reward model, independent of future prediction, that penalizes actual risk.}
    \vspace{-10pt}
    \label{fig:teaser}
\end{figure}

Reward learning from videos is closely related to the video prediction task. Video likelihood or prediction uncertainty can be used to rank driving behaviors~\cite{Escontrela2023NeurIPS, Gao2024NeurIPS, Huang2024ECCV}. The assumption is that trajectories resembling expert maneuvers should be easier to predict, while risky or suboptimal actions yield higher uncertainty. However, this assumption frequently breaks down (\figref{fig:teaser}). Prediction models are sensitive not only to genuine driving errors but also to inherently uncertain scenarios such as intersections or rare but safe maneuvers. In such cases, uncertainty stems from multi-modal or rare futures, not from poor driving, leading to misclassification of safe behavior as undesirable.

This limitation originates from the data used to train video prediction models. They are typically trained on expert demonstrations, providing insufficient exposure to collisions, infractions, and borderline driving behavior. As a result, they lack an explicit notion of driving quality and cannot reliably differentiate between rare safe events and genuinely unsafe actions. Paradoxically, incorporating suboptimal data to improve robustness conflicts with the predictive objectives of these models, which assume coherent trajectories.

\begin{figure}[t]
    \centering
    \includegraphics[width=0.95\linewidth]{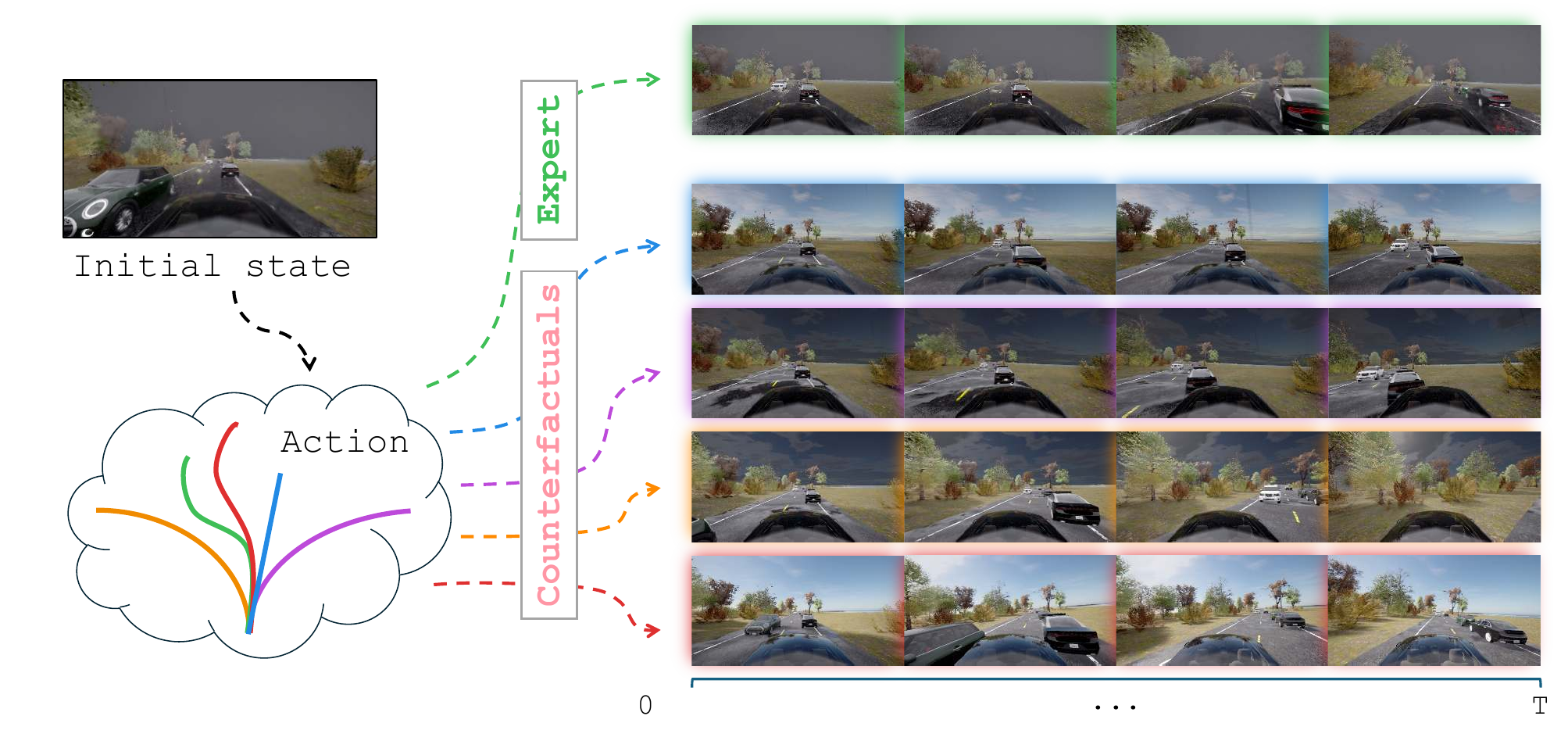}
    \caption{\textbf{Counterfactual CARLA (COCA)}. From a shared initial state, such as overtaking a parked vehicle (top left), we generate a fixed set of rollouts (right). In addition to the expert, we force 4 predefined interventions (bottom left): driving straight, steering left/right, and applying full throttle. This counterfactual structure captures a wide range of driving quality, which is necessary for training the reward model.
    }
    \vspace{-15pt}
    \label{fig:coca}
\end{figure}

To address this gap, we propose learning a dedicated reward model directly from observations. Our key insight is that access to controlled counterfactual scenarios enables a precise supervision signal on driving success and failure. We construct \textbf{Counterfactual CARLA (COCA)}, a dataset in which diverse driving behaviors, including collisions and infractions, branch from a common initial state (\figref{fig:coca}). We train a reward prediction model (\textbf{RELACS}) that operates independently of video prediction and is designed to score the quality of driving behavior, not its predictability. Benefiting from recent advances in foundation models, we encode long sequences to capture temporal context critical for recognizing emerging risks and evaluating overall task progress.

Despite being trained entirely in simulation, our model generalizes to real-world data. We show that it reliably ranks driving quality in crash videos from the wild. Most importantly, we demonstrate the practical value of our reward model for \textbf{data filtering}: selecting only the top $50\%$ highest-scoring data preserves downstream driving performance while cutting data usage by half. This highlights driving quality prediction as an effective mechanism for dataset curation and efficiency. Our contributions can be summarized as follows:
\begin{itemize}
\item \textbf{COCA:} A curated set of counterfactual driving scenarios in CARLA\cite{Dosovitskiy2017CORL} spanning a broad spectrum of driving behaviors.
\item \textbf{RELACS:} A reliable driving evaluator that distinguishes between inherent uncertainty and actual risk without relying on future prediction.
\item \textbf{Sim-to-real generalization:} Superior zero-shot ranking performance on real-world driving datasets (MM-AU~\cite{Fang_2024_CVPR} and Nexar~\cite{nexar2025dashcamcollisionprediction}) that include challenging crash and near-crash events.
\item \textbf{A demonstration of data curation:} Utilizing RELACS to filter and retain only high-scoring trajectories preserves closed-loop driving performance, reducing data requirements by up to 50\%. 
\end{itemize}
\section{Related Work}
\label{sec:rw}
\boldparagraph{Reward Functions in Autonomous Driving} 
Existing reward functions estimate driving quality through handcrafted rule sets involving lane-keeping, traffic compliance, and collision-free motion. These metrics are usually derived from privileged information such as HD maps, agent states, or oracle sensors~\cite{Toromanoff2020CVPR, Zhang2021ICCV}. While such rewards provide accurate signals in simulation pipelines, \eg, planning in CARLA~\cite{Li2024ECCV, Wang2025ICLR}, generative motion planners on Waymo Motion and nuPlan~\cite{Hu2024ECCV}, or multi-agent planning frameworks~\cite{Cusumano-Towner2025ARXIV}, they are not directly applicable to vehicle-mounted camera recordings where such information is missing or noisy. 
Even when perception modules (\eg, map predictors~\cite{Liao2023ICCV}, 3D detectors~\cite{Li2022ECCV}) are used to approximate these signals~\cite{Wang2024CVPR}, errors in upstream components degrade reward accuracy, especially in out-of-distribution scenarios. 

\boldparagraph{Reward Learning from Observations} 
To overcome these limitations, several works explore learning rewards directly from visual observations. Early approaches define rewards based on task progress by identifying key intermediate steps~\cite{Sermanet2017RSS, Sermanet2018ICRA} or by estimating the distance to a goal state~\cite{Lee2021NeurIPS, Liu2018CORL, Singh2019RSS}. Temporal dynamics have been incorporated by computing distances to expert trajectories in a learned video embedding space~\cite{Chen2021RSS, Ma2023ICLR, Zakka2021CORL}. GANs have also been employed to learn rewards by training discriminators that distinguish expert demonstrations from generated state transitions~\cite{Peng2021TOG, Torabi2019ICMLW, Zolna2020CORL, Jaegle2021ICML}. 

Video generation models based on GPT-style architectures have been used to define rewards via the log-likelihood of predicted future observations~\cite{Yan2021ARXIV, Escontrela2023NeurIPS}. More recent work has explored diffusion-based approaches to reward modeling, either by learning directly from expert behavior~\cite{Huang2024ECCV} or by contrasting planners trained on low- and high-reward behavior distributions~\cite{Nuti2023NeurIPS}. A notable example in the context of autonomous driving is Vista~\cite{Gao2024NeurIPS}, which leverages diffusion models to generate diverse future rollouts and quantifies uncertainty based on the variance across these samples. 
More recent work learns reward models from pairwise comparisons using curated VLM-based feedback datasets~\cite{Huang2024ARXIV}.

\boldparagraph{Data Curation with a Reward Model}
Learning from failed demonstrations~\cite{Hertel2021IROS} or demonstrations of mixed quality~\cite{Lee2020IROS, Tangkaratt2020ICML, Xu2022ICML}, including in the context of inverse RL~\cite{Brown2019ICML, Shiarlis2016AAMAS}, has a long-standing history in robotics. 
Reward models enable exploration beyond expert demonstrations by identifying high-quality behaviors and informative failure cases. A recent trend in robotics is to leverage such models to filter or reweight demonstrations of varying quality to improve behavior cloning~\cite{Ma2024ARXIV, Zhang2025ARXIV, Chen2025ARXIV}.
In contrast, training data in driving is typically fixed, with only a few attempts to mitigate covariate shift using suboptimal demonstrations, such as failure cases from existing planners~\cite{Arasteh2024ARXIV} or rollouts generated by latent world models~\cite{Popov2025ARXIV}.
These approaches, however, do not employ a reward model to quantify the usefulness of data or guide data selection. In this work, we demonstrate how a learned reward model can be utilized to identify high-quality driving sequences, thereby improving data efficiency.

\section{Methodology}
\label{sec:method}

\begin{figure}[t]
    \centering
    \begin{subfigure}{0.48\textwidth}
        \centering
        \includegraphics[width=\linewidth]{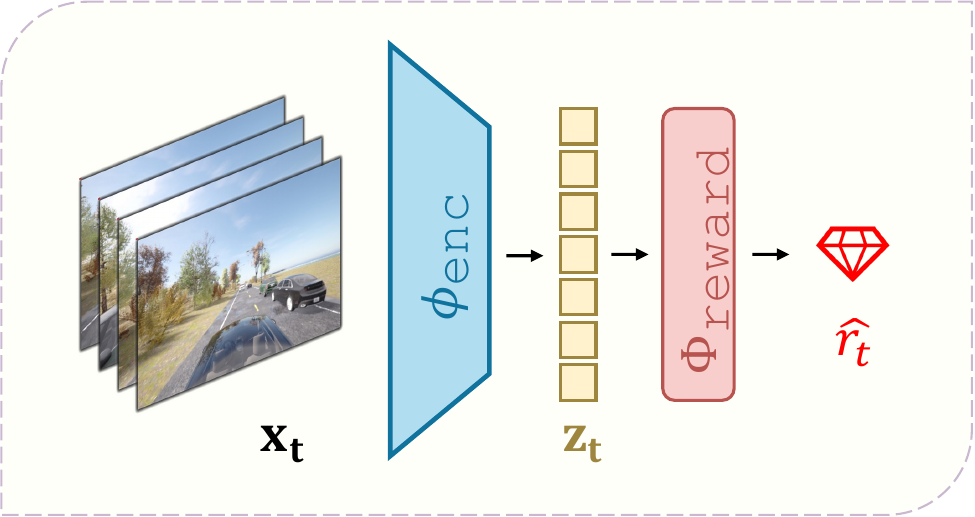}
        \caption{Reward Prediction}
        \label{fig:method_a}
    \end{subfigure}
    \begin{subfigure}{0.48\textwidth}
        \centering
        \includegraphics[width=\linewidth]{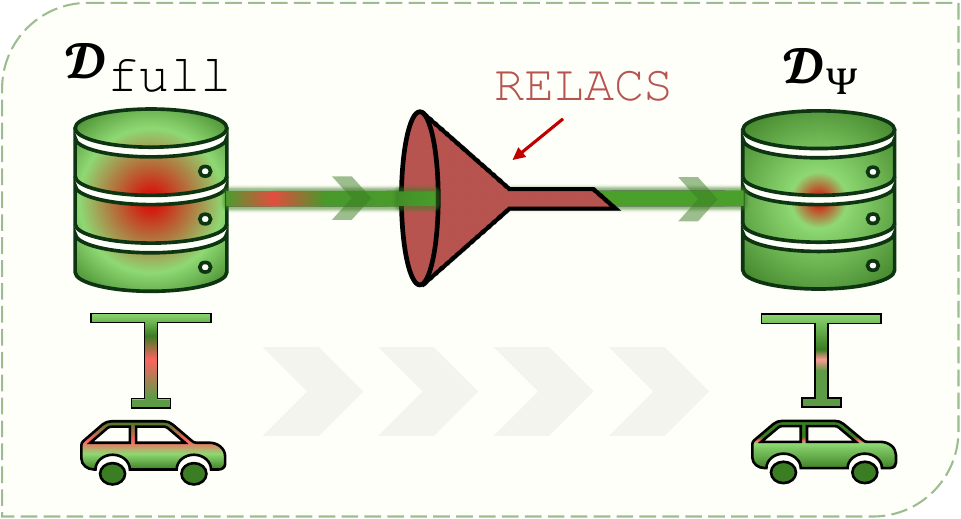}
        \caption{Data Curation}
        \label{fig:method_b}
    \end{subfigure}
    \caption{\textbf{Reward Model and Data Curation.} \textbf{(a)} Given an input video segment $\bx_t$, we first encode the video with $\phi_{\text{enc}}$ and pass the output tokens to $\Phi_{\text{reward}}$, which predicts a scalar reward $\hat{r}_t$. \textbf{(b)} We illustrate how our reward model can be used as an effective data filter to select a high-quality subset $\cD_{\Psi}$ of the full driving dataset $\cD_{\text{full}}$ to improve data efficiency in behavior cloning. 
    }
    \vspace{-10pt}
    \label{fig:method}
\end{figure}

In this section, we detail the methodology behind our proposed driving evaluator. We begin by describing the Counterfactual CARLA (COCA) dataset (\figref{fig:coca}), which is essential for learning fine-grained behavioral distinctions. Next, we outline the architecture of our pipeline (\figref{fig:method_a}) and then introduce our reward formulation, proposing a novel state value formulation for foresight. Finally, we demonstrate the practical utility of our approach by formalizing how the learned reward model can be deployed as an automated data filtering mechanism to curate high-quality datasets for downstream policy learning (\figref{fig:method_b}).

\subsection{Counterfactual Scenario Design}
To ensure robustness across a wide range of driving behaviors, we construct Counterfactual CARLA (COCA), a dataset of counterfactual driving scenarios using the CARLA\cite{Dosovitskiy2017CORL} simulator. Each scenario is defined by a fixed initial state from which multiple rollouts are generated by applying distinct control strategies. These include both expert policies and interventions designed to produce suboptimal or unsafe behavior. Specifically, for each route, we execute five rollouts: one from the privileged expert policy PDM-Lite~\cite{Sima2024ECCV} and four with predefined interventions: driving straight, turning left, turning right, and applying full throttle (\figref{fig:coca}). 

As a result, each scenario spans a trajectory spectrum, from successful expert navigation to various infractions, such as collisions, off-road driving, or traffic violations. This counterfactual branching structure is necessary for a reward model to learn fine-grained distinctions in driving quality and generalize beyond the expert distribution (\tabref{tab:ablation_data}).

We collect counterfactuals on CARLA (v0.9.15) by following Town13 routes from the CarlaGarage benchmark~\cite{Jaeger2023ICCV}, resulting in 10,367 video clips with durations ranging from 24 to 120 frames at 4 FPS. Each route corresponds to a unique scenario type, and we collect 50 distinct routes per type. 
We provide additional details regarding data collection, such as low-level control commands, in Appendix.

\subsection{Reward Prediction}
Given a video segment $\bx_t \in \mathbb{R}^{T \times H \times W \times 3}$ of $T$ frames, where $t$ is the segment index, our goal is to learn a function $f$ that maps the driving behavior observed in $\bx_t$ to a scalar reward $r_t$: $f(\bx_t) \mapsto r_t$.

\label{sec:model}
\boldparagraph{Video Representation}
Instead of processing raw frames directly, we first encode each video segment into a latent representation using recent advances in foundation models. 
Each segment $\bx_t$ is tokenized into $\bz^\prime$ with an encoder $\phi_\text{enc}$: 
\begin{equation}
\bz^\prime_t = \phi_\text{enc}(\bx_t), \quad \bz^\prime_t \in \nR^{T^\prime \times H^\prime \times W^\prime \times C},
\end{equation}
where $T^\prime, H^\prime, W^\prime$ denote the compressed temporal and spatial dimensions, and $C$, the hidden dimension. 
We compare two approaches (\tabref{tab:ablation_enc}): (1) Encoding frames independently using an image-level foundation model, \ie DINOv2~\cite{Oquab2024TMLR}, which only compresses spatial axes, \ie $T^{\prime} = T$, and emphasizes semantic content. (2) Encoding the video segment using a causal video tokenizer, Cosmos~\cite{Nvidia2025Cosmos}, which is designed for real-time physical systems and can produce compressed token representations at various spatio-temporal resolutions. 

\boldparagraph{Reward Model}
Given $\bz^\prime_t \in \nR^{T^\prime \times H^\prime \times W^\prime \times C}$ for a video segment, we flatten the temporal and spatial dimensions, resulting in $\bz_t$, a sequence of $T^\prime \cdot H^\prime \cdot W^\prime$ tokens. These are processed causally by an autoregressive transformer decoder $\Phi_\text{reward}$. After the final token of each segment, we apply a lightweight MLP head to predict a driving-related quantity:
\begin{equation}
\hat{r}_t = \Phi_{\text{reward}}(\bz_t), ~ \hat{r}_t \in [0,1]
\end{equation}
where $\hat{r}_t$, a scalar between $0$ and $1$, denotes the predicted reward that explains the driving quality. 

\subsection{Reward Specification}
\label{sec:reward_formulation}
For reward specification, we adopt a holistic view of driving behavior. Specifically, we base our reward on CARLA’s official \textit{Driving Score} (DS), the metric used to evaluate driving agents~\cite{Dosovitskiy2017CORL}. DS is defined as the product of \textit{Route Completion} (RC) and \textit{Infraction Penalty} (IP).


\boldparagraph{Infraction Penalty $r_t^\text{(IP)}$}
\textit{Infraction Penalty} (IP) penalizes unsafe behavior by multiplicatively reducing the score from an initial value of 1.0 according to infraction severity, \eg, 0.5 for pedestrian collisions and 0.6 for vehicle collisions, down to a minimum of 0.

\boldparagraph{State Value $r_t^\text{(SV)}$} While IP reflects the local outcome of potentially unsafe behavior, it is equally important to identify the states that lead to such outcomes. To this end, we define a \textit{State Value} (SV) function that accounts for penalties incurred in future segments. Given the infraction penalty $r_t^\text{(IP)}$ of segment $t$, we define the state value of that segment based on the infraction penalties observed in the following segments over a horizon $H$:
\begin{equation}
\label{eq:sv}
r_t^\text{(SV)} = \frac{1}{H}\sum_{t'=t}^{t+H}\prod_{k=0}^{t'-t}r_{t+k}^\text{(IP)}
\end{equation}

This formulation reflects the average global infraction penalty that would be observed as a result of events occurring in horizon when starting from segment $t$. We empirically (\tabref{tab:ablation_h}) set $H=2$ where $T$ is set to $16$ following~\cite{Nvidia2025Cosmos}.


We use SV prediction as the assigned reward at inference, \ie, $\hat{r}_t = \hat{r}_t^\text{(SV)}$.

\boldparagraph{Distance Covered $r_t^\text{(DC)}$} 
While avoiding infractions is paramount for safety, the overall performance of an autonomous agent is also fundamentally tied to ego-progress. Therefore, we extend RELACS to incorporate \textit{Distance Covered} (DC) as an auxiliary prediction head. While the standard Route Completion (RC) metric measures the fraction of a given route completed, DC, which is RC times the known route length, provides a map-free, continuous progress signal. Predicting DC alongside SV provides a richer learning signal during training, ensuring the latent representations encode both safety and progress. See Appendix for additional details and ablations regarding reward components.

\subsection{Reward Model for Data Filtering}
\label{sec:filtering_method}
To demonstrate the usefulness of our reward model $\Phi_{\text{reward}}$, we use it as a behavior quality estimator for data filtering. Let $\cD_{\text{full}}$ denote the complete dataset available for behavior cloning. Each sample is first encoded using $\phi_{\text{enc}}$, and the resulting representation is passed through the reward model $\Phi_{\text{reward}}$. We then apply a selection rule $\Psi(\cdot)$ to the reward predictions to construct a higher-quality subset of the data, denoted by $\cD_\Psi$. Concretely, the filtered subset $\cD_\Psi$ is obtained by applying this rule to every sample $\bx_t \in \cD_{\text{full}}$:
\begin{equation}
\label{eq:filter}
\cD_{\Psi} = \left\{\bx_t \in \cD_{\text{full}} \mid 
\Psi\Big(\Phi_{\text{reward}}\big(\phi_\text{enc}(\bx_t)\big)\Big) = 1\right\}
\end{equation}

We take a behavior cloning agent trained on $\cD_{\text{full}}$ as our baseline. We then train additional behavior cloning agents with the same architecture, but using the filtered subset $\cD_\Psi$ instead of the full dataset during policy learning. This setup enables us to investigate how reward-guided data filtering affects the resulting policy behavior by altering the quality of the training data. Specifically, if the reward model accurately isolates optimal driving behavior, we expect the policy trained on a smaller subset $\cD_\Psi$ to achieve performance comparable, or even superior, to the baseline trained on $\cD_{\text{full}}$. Demonstrating this would increase data efficiency by reducing the computational and storage burdens of policy learning without compromising driving performance.

\subsection{Implementation Details} 
For each video in COCA, we sample five overlapping segments to train on, each 4 seconds long. By default, we use the continuous video tokenizer from Cosmos~\cite{Nvidia2025Cosmos} with temporal and spatial compression rates of 8 and 16, respectively, as the visual encoder $\phi_\text{enc}$. For the reward model $\Phi_{\text{reward}}$, we use a light-weight transformer decoder architecture. We use the Adam\cite{kingma2017adammethodstochasticoptimization} optimizer with a learning rate of $1 \times 10^{-4}$. We train our model for 50 epochs using a batch size of 8 on 2 $\times$ L40S GPUs. We provide additional implementation details in Appendix.

\section{Experiments}
\label{sec:result}

In this section, we focus on investigating the performance and utility of RELACS through extensive experiments. Specifically, we design experiments to answer the following questions: 
\begin{itemize}
    \item Does RELACS reliably distinguish between suboptimal driving and expert driving?
    \item Can RELACS evaluate driving behaviors in a realistic closed-loop environment?
    \item Can RELACS serve as a data curation tool for robust policy learning?
    \item How do design choices affect the final performance?
\end{itemize}

\subsection{Driving Quality Ranking Performance}
\label{subsec:accuracy}

The core utility of a reward model lies in its ability to consistently penalize suboptimal behavior while rewarding optimal execution. Followingly, we evaluate whether RELACS can reliably distinguish expert driving from suboptimalities by testing its ranking performance on real-world driving samples.

\boldparagraph{Datasets} We evaluate the reward accuracy of RELACS on two real-world driving datasets: MM-AU~\cite{Fang_2024_CVPR} and Nexar Dashcam Collision Prediction Dataset\cite{nexar2025dashcamcollisionprediction}. These are large-scale datasets of in-the-wild dashcam driving videos containing accidents. Although they do not include reward-like labels, they provide temporal annotations, including the start time of suboptimal driving and the exact time of the accident. 

Our evaluation protocol leverages these temporal labels to extract two segments from each video: an expert segment (frames preceding abnormality onset) and a suboptimal segment (a clip centered around the accident). We remove videos that lack sufficient frames for either segment and exclude accidents that do not involve the ego vehicle, since the reward model evaluates ego-driving quality. As a result, we construct a curated subset of approximately 4K videos (2K expert–suboptimal pairs) from MM-AU and 1.5K videos (750 pairs) from the Nexar Dashcam Collision Prediction Dataset. This paired, within-video comparison isolates differences in ego behavior while controlling for scene context, enabling a direct assessment of the reward model’s ability to distinguish expert from suboptimal driving. 

\boldparagraph{Baselines} We compare RELACS against two baselines that represent distinct paradigms in driving evaluation. To represent likelihood-based approaches, we compare against Vista~\cite{Gao2024NeurIPS}, a generative driving world model trained on extensive real-world driving datasets. 
Vista estimates driving quality as the variance among sampled frames, which directly correlates with uncertainty in the environment. 
Furthermore, to capture the recent trend of leveraging general-purpose VLMs for driving assessment~\cite{Hou2025NeurIPS}, we employ InternVL~\cite{Chen2024ARXIV}. Specifically, we evaluate the InternVL-2.5-8B checkpoint. Note that all models, including ours, are evaluated zero-shot on real-world datasets. See Appendix for additional details such as the prompt used for InternVL.

\boldparagraph{Metrics}To quantitatively assess reward accuracy, we measure the difference between rewards assigned to the expert and suboptimal clip from the same video. Because raw reward values inherently differ in scale and distribution across models, we first standardize the assigned scores across the dataset to ensure a fair comparison. 
Let $\hat{r}_i^{\text{sub}}$ and ${\hat{r}_i^{\text{exp}}}$
denote the standardized reward scores for the suboptimal and expert segments of the $i^\text{th}$ video, respectively. The primary evaluation metric, which we denote as $\Delta r$, is computed as the mean of the differences between these segments across all $N$ pairs in the dataset:
\begin{equation}
    \Delta r = \frac{1}{N} \sum_{i=1}^{N}{ {\hat{r}_i^{\text{exp}}} - \hat{r}_i^{\text{sub}}}
\end{equation}
This metric isolates the differentiation capacity of the models; a robust reward model should consistently assign higher scores to the expert segments compared to the suboptimal segments, yielding a pronounced positive gap. Additionally, we report Spearman’s rho ($\rho$) and Kendall’s tau ($\tau$), which quantifies the rank correlation between predicted rewards and ground-truth ordering.

\begin{table}[b]
\footnotesize
\centering
\caption{\textbf{Zero-Shot Real-World Evaluation.} Despite being trained entirely in simulation, RELACS outperforms both baselines by achieving superior ranking ($\rho$ and $\tau$) and stronger differentiation ($\Delta r$) between safe and unsafe behaviors. }
\setlength{\tabcolsep}{11pt} 
\begin{tabular}{@{} l c c c c c c @{}}
\toprule
& \multicolumn{3}{c}{\textbf{Nexar\cite{nexar2025dashcamcollisionprediction}}} & \multicolumn{3}{c}{\textbf{MM-AU\cite{Fang_2024_CVPR}}} \\
\cmidrule(lr){2-4} \cmidrule(l){5-7}
\textbf{Method} & $\rho\uparrow$ & $\tau\uparrow$ & $\Delta r\uparrow$ & $\rho\uparrow$ & $\tau\uparrow$ & $\Delta r\uparrow$ \\
\midrule
Vista\cite{Gao2024NeurIPS}   & 0.09 & 0.08 & 0.17 & 0.12 & 0.10 & 0.23 \\
InternVL~\cite{Chen2024ARXIV} & 0.15 & 0.14 & 0.21 & 0.38 & \textbf{0.35} & 0.73 \\
\rowcolor{gray!15} 
RELACS (Ours)   & \textbf{0.33} & \textbf{0.27} & \textbf{0.51} & \textbf{0.43} & \textbf{0.35} & \textbf{0.76} \\
\bottomrule
\end{tabular}
\vspace{-10pt}
\label{tab:eval1}
\end{table}

\boldparagraph{Results} As summarized in \tabref{tab:eval1}, RELACS outperforms both baselines across all metrics and datasets. Looking at the primary differentiation metric $\Delta r$, the pronounced positive gap confirms that RELACS consistently assigns higher scores to normal driving segments and successfully penalizes suboptimal behavior. The rank correlation metrics further validate this consistency, with RELACS achieving the highest $\rho$ and $\tau$ across both datasets. 

\begin{figure}[t]
    \centering
    \begin{subfigure}{0.49\textwidth}
        \centering
        \includegraphics[width=\linewidth]{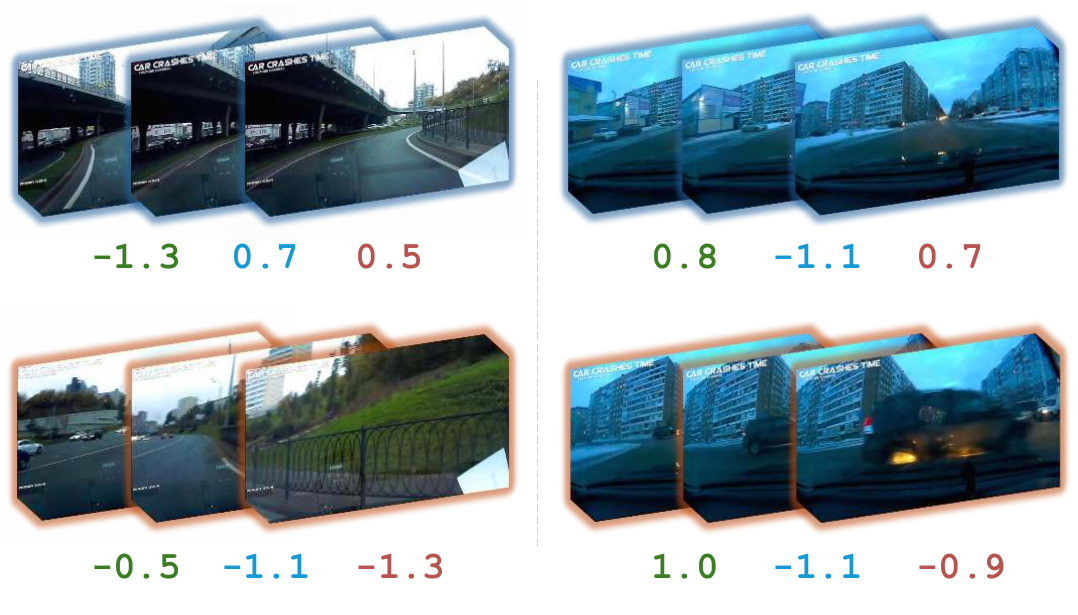}
        \caption{MM-AU\cite{Fang_2024_CVPR}}
        \label{fig:qual_a}
    \end{subfigure}
    \hfill
    \begin{subfigure}{0.49\textwidth}
        \centering
        \includegraphics[width=\linewidth]{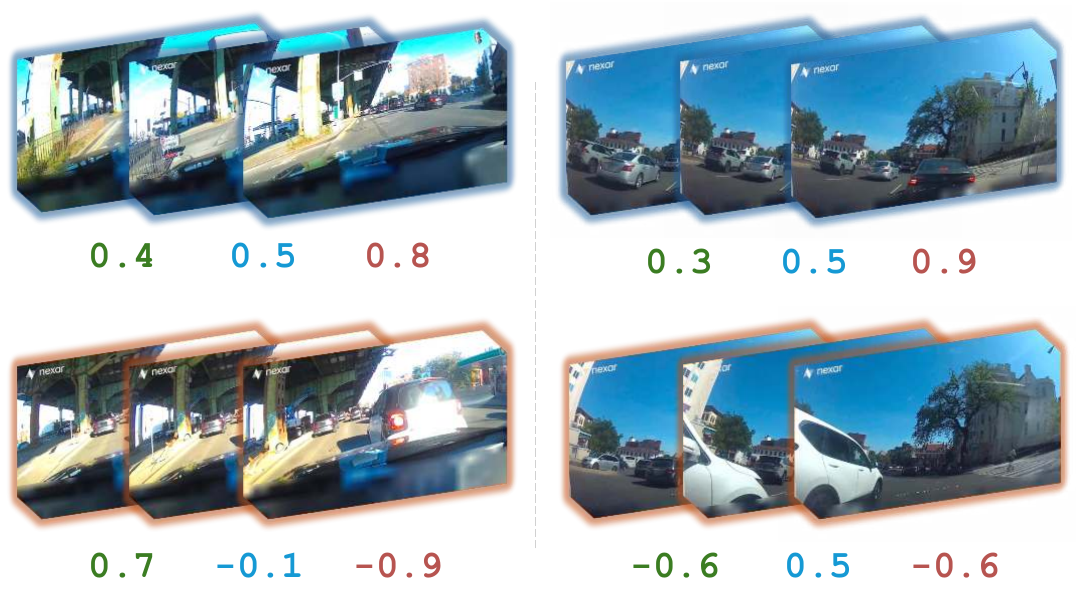}
        \caption{Nexar\cite{nexar2025dashcamcollisionprediction}}
        \label{fig:qual_b}
    \end{subfigure} 
    \caption{\textbf{Qualitative Comparison.} 
    We qualitatively compare reward predictions of \textcolor{relacs}{RELACS} to \textcolor{vista}{Vista} and \textcolor{internvl}{InternVL} on two scenarios from MM-AU (\subref{fig:qual_a}) and Nexar (\subref{fig:qual_b}). Expert driving on the top row should be scored higher than suboptimal on the bottom.}
    \vspace{-10pt}
    \label{fig:exp1_qual}
\end{figure}

InternVL demonstrates comparable success on MM-AU but severely degrades on the Nexar dataset. A likely explanation lies in the dataset compositions: MM-AU consists of explicit collisions, whereas the Nexar dataset incorporates near-miss scenarios as well. While RELACS can identify the underlying ego-action suboptimality and decrease the score in anticipation of a bad outcome thanks to our state value formulation, InternVL struggles without the explicit visual cue of a crash (\figref{fig:qual_b}). Additionally, InternVL is a massive model with approximately 8B parameters, resulting in an inference time of 0.61 seconds per clip. Our lightweight architecture has only 50M parameters and achieves significantly faster inference at 0.07 seconds. 

The likelihood-based Vista lags significantly behind across all evaluations. We discuss the fundamental reason for this failure in the following analysis.

\begin{figure}[t]
    \centering
    \begin{subfigure}{0.55\textwidth}
        \centering
        \includegraphics[width=\linewidth]{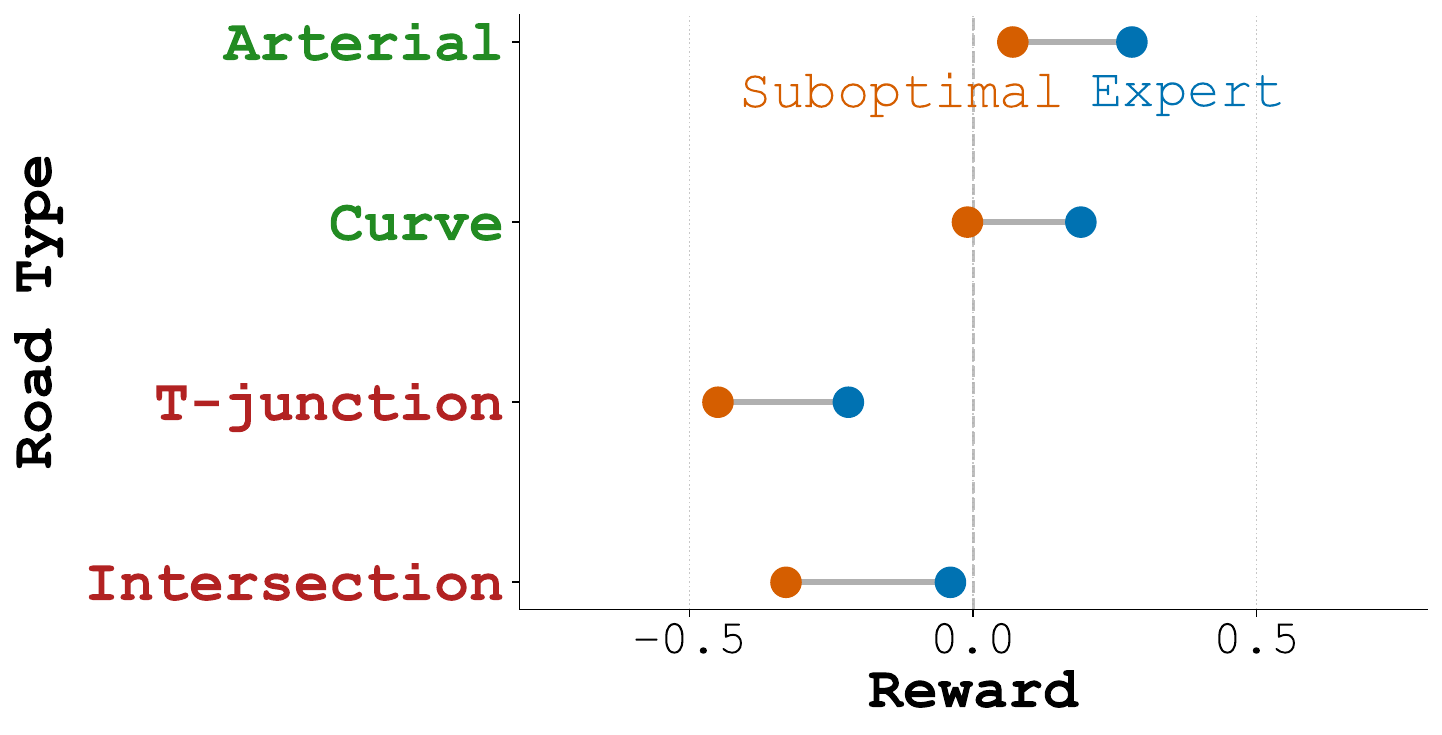}
        \caption{Vista\cite{Gao2024NeurIPS} (Likelihood-based)}
        \label{fig:unc_a}
    \end{subfigure}
    \begin{subfigure}{0.38\textwidth}
        \centering
        \includegraphics[width=\linewidth]{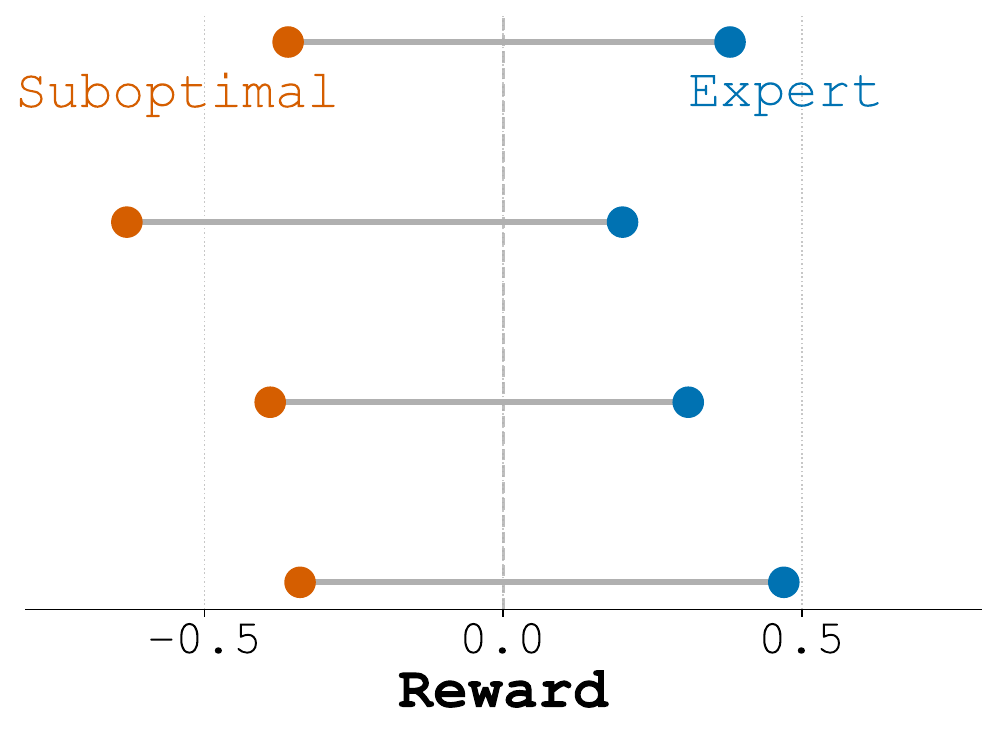}
        \caption{RELACS}
        \label{fig:unc_b}
    \end{subfigure}
    \caption{\textbf{Uncertainty vs. Risk on MM-AU\cite{Fang_2024_CVPR}}. We compare the mean standardized reward assigned by \textbf{(a)} Vista and \textbf{(b)} RELACS to expert and suboptimal clips across four distinct road types. While likelihood-based baseline Vista scores suboptimal clips with \textcolor{mygreen}{low-uncertainty} higher than expert clips with \textcolor{myred}{high-uncertainty}, RELACS maintains a clear margin between safe and unsafe behaviors across all road types.}
    \label{fig:exp1}
    \vspace{-10pt}
\end{figure}

\boldparagraph{Inherent Uncertainty \vs Actual Risk} As hypothesized in \secref{sec:intro}, a fundamental flaw in using likelihood as a reward proxy is that it tends to penalize environmental uncertainty rather than actual driving risk. To empirically demonstrate this, we leverage the road type annotations provided in the MM-AU dataset. We categorize the road types into high-uncertainty environments (Intersections, T-junctions) and lower-uncertainty environments (Arterials, Curves). We exclude Ramp samples because they are heavily underrepresented in the dataset. By comparing the standardized mean scores assigned by Vista and RELACS across these specific scenarios, we evaluate whether the models can disentangle inherent uncertainty from actual risk. See Appendix for qualitative samples illustrating the visual uncertainty differences between these road types.

As hypothesized, Vista conflates environmental uncertainty with driving risk (\figref{fig:exp1}). It tends to assign lower scores to inherently uncertain scenes rather than penalizing actual risk. Consequently, the rewards given by Vista to suboptimal segments in Arterial and Curve remain higher than the rewards given to expert clips in T-junction and Intersection (\figref{fig:unc_a}). RELACS, by contrast, disentangles risk from uncertainty (\figref{fig:unc_b}): It maintains positive scores for expert behavior regardless of whether the environment is low-uncertainty or high-uncertainty; simultaneously assigning negative scores to suboptimal behaviors across all four.

\boldparagraph{Qualitative Comparison} We qualitatively compare RELACS to Vista and InternVL in \figref{fig:exp1_qual}. 
Vista mainly penalizes trajectories that safely steer into visually unknown areas, including safe ones, and frequently fails to adequately penalize genuinely faulty actions (\figref{fig:qual_a}), showcasing the problem with likelihood-based rewards.
Furthermore, InternVL may exhibit sensitivity to visual quality rather than driving performance under certain environmental conditions. In a low-quality snowy scenario (\figref{fig:qual_a}, right), it assigns similarly low scores to both expert and suboptimal clips from the same video. 
On Nexar, InternVL struggles with near misses and assigns overly optimistic scores to dangerous situations (\figref{fig:qual_b}, right).  
Overall, RELACS remains robust across such challenges and maintains a reliable margin between expert and suboptimal driving. 

\subsection{Closed-Loop Policy Comparison}
While the previous section demonstrates that RELACS can reliably rank pre-recorded human driving, autonomous agents are typically evaluated in dynamic, closed-loop environments. 
To investigate whether RELACS can serve as a robust zero-shot evaluator for simulated policies, we interface our model with the NAVSIM~\cite{Dauner2024NeurIPS} closed-loop simulator. We utilize a 3DGS-based reconstruction approach~\cite{Li2025Arxiv} to render 
rollouts based on diagnostic trajectories which are then evaluated by RELACS. We focus on two distinct scenarios to test the model's 
ability to judge \textbf{safety} and \textbf{progress}.

\begin{figure}[t]
    \begin{subfigure}{0.35\textwidth}
        \centering
        \includegraphics[width=\linewidth]{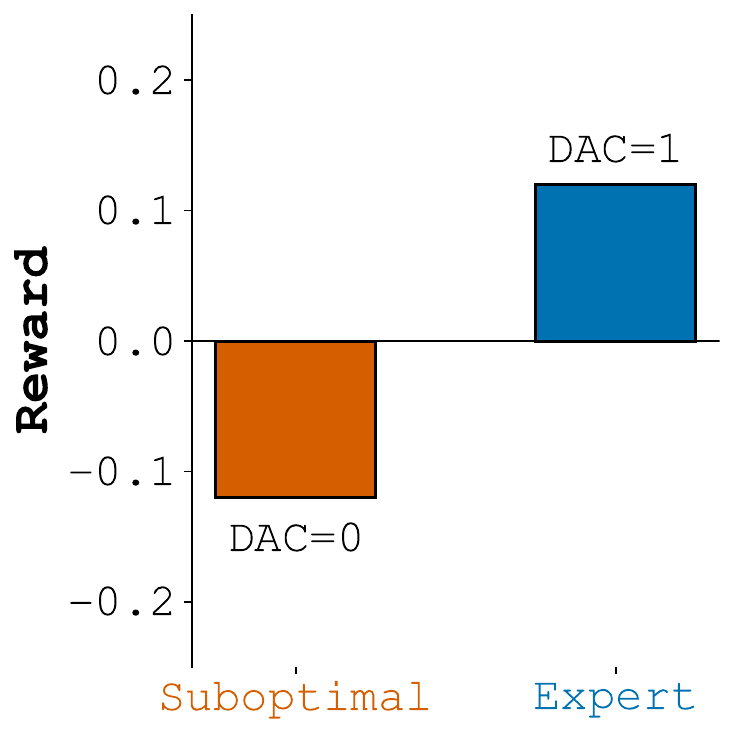}
        \caption{Safety}
        \label{fig:navsim_a}
    \end{subfigure}
    \hfill
    \begin{subfigure}{0.55\textwidth}
        \centering
        \includegraphics[width=\linewidth]{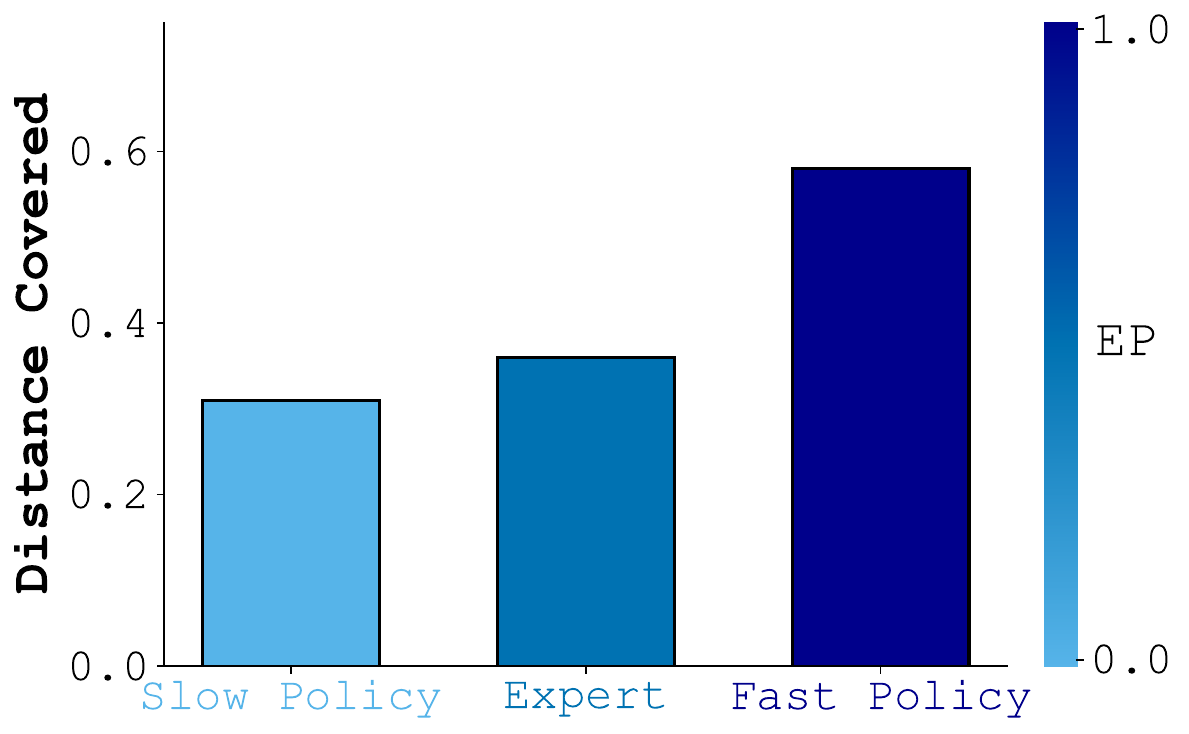}
        \caption{Progress}
        \label{fig:navsim_b}
    \end{subfigure}  
    \caption{\textbf{Policy Evaluation in NAVSIM\cite{Dauner2024NeurIPS}}. \textbf{(a)} RELACS correctly assigns a positive mean standardized reward to the human expert and a negative reward to a suboptimal policy that drifts off-road, mirroring NAVSIM’s Drivable Area Compliance (DAC) metric. \textbf{(b)} RELACS can capture changes in speed via Distance Covered (DC) predictions for three different policies in accordance with their Ego Progress (EP) scores.}
    \vspace{-10pt}
    \label{fig:exp2}
\end{figure}

In the first scenario, we evaluate policy safety by comparing the ground-truth human expert trajectory against a suboptimal policy (simulated using an end-to-end planner~\cite{Li2024Arxiv}) that consistently drifts off the road. According to NAVSIM's Drivable Area Compliance (DAC) metric, the human expert achieves a perfect DAC score of 1.0, while the suboptimal policy scores 0.0. RELACS successfully mirrors this safety constraint, assigning a positive mean standardized reward to the expert and a strictly negative reward to the off-road policy (\figref{fig:navsim_a}).

In the second scenario, we evaluate agent progress by comparing three in-lane policies (simulated using a rule-based planner~\cite{Treiber2000}): a slow agent, the human expert, and a fast agent. These policies naturally yield increasing Ego Progress (EP) scores in NAVSIM. Distance Covered (DC) predictions of RELACS correlate with the EP metric, showing its kinematic grounding (\figref{fig:navsim_b}). 

Together, these results demonstrate that RELACS can 
judge a policy outcome in terms of safety and progress in a closed-loop environment. We provide additional qualitative analysis in Appendix. 

\subsection{Data Curation with RELACS}
Having established that our model can reliably evaluate driving quality, we now investigate its utility as a practical data curation tool.

\boldparagraph{Filtering} Given a behavior cloning dataset $\cD_{\text{full}}$, we first compute the reward for every segment using RELACS. We define a selection rule $\Psi_\alpha$ parameterized by a retention ratio $\alpha \in \{0.1, 0.2, \dots, 1.0\}$. For a given $\alpha$, the rule retains the top $\alpha$ fraction of segments ranked by their assigned scores. Varying $\alpha$ produces 10 subsets, ranging from the highest-scoring 10\% of the data to the full dataset.

\boldparagraph{Evaluation Setting} We evaluate the downstream impact of this filtering on two state-of-the-art policies: the widely used TransFuser++~\cite{Zimmerlin2024ARXIV} and the recently proposed diffusion policy, BridgeDrive~\cite{Liu2026ICLR}. Using the dataset proposed by \cite{Zimmerlin2024ARXIV} as $\cD_{\text{full}}$, we train agents across 10 retention ratios for each policy. We follow the training protocols of the original setups, with minor adjustments for practical reasons (setting batch size to 32, distributed across 32 GPUs). The resulting policies are evaluated on Bench2Drive~\cite{Jia2024NeurIPS}. We compare RELACS against two baselines: random subset selection and reward-guided filtering using InternVL.

\begin{figure}[t]
    \centering
    \begin{subfigure}{0.32\textwidth}
        \centering
        \includegraphics[width=\linewidth]{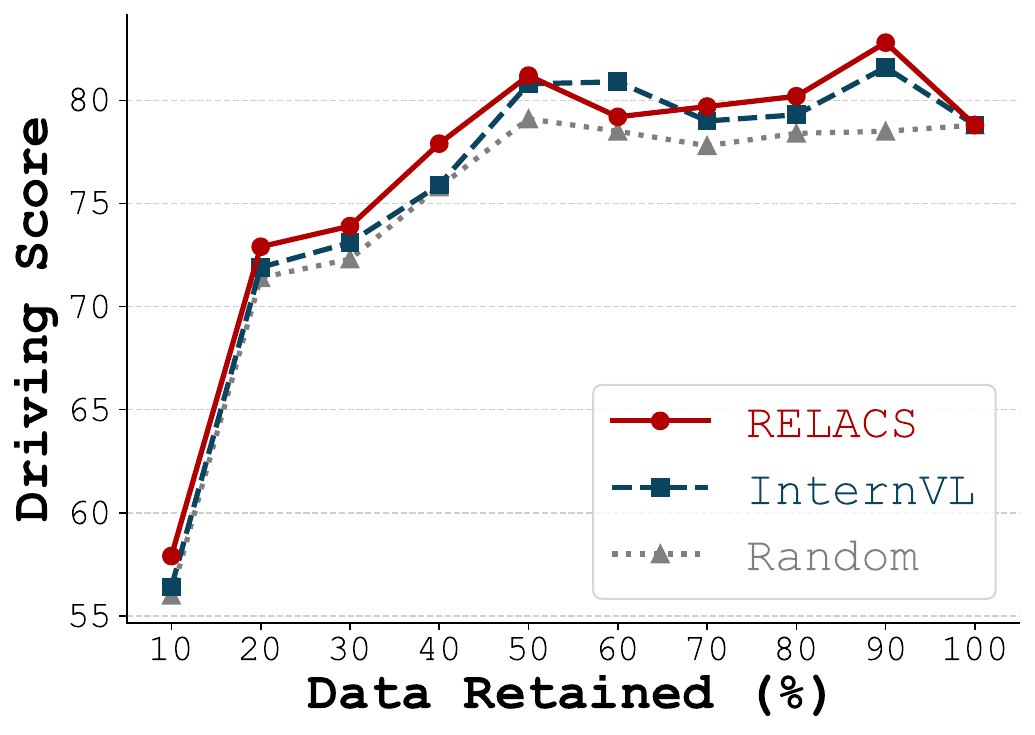}\caption{TransFuser++\cite{Zimmerlin2024ARXIV}}
        \label{fig:filter_a}
    \end{subfigure}
    \hfill
    \begin{subfigure}{0.32\textwidth}
        \centering   \includegraphics[width=\linewidth]{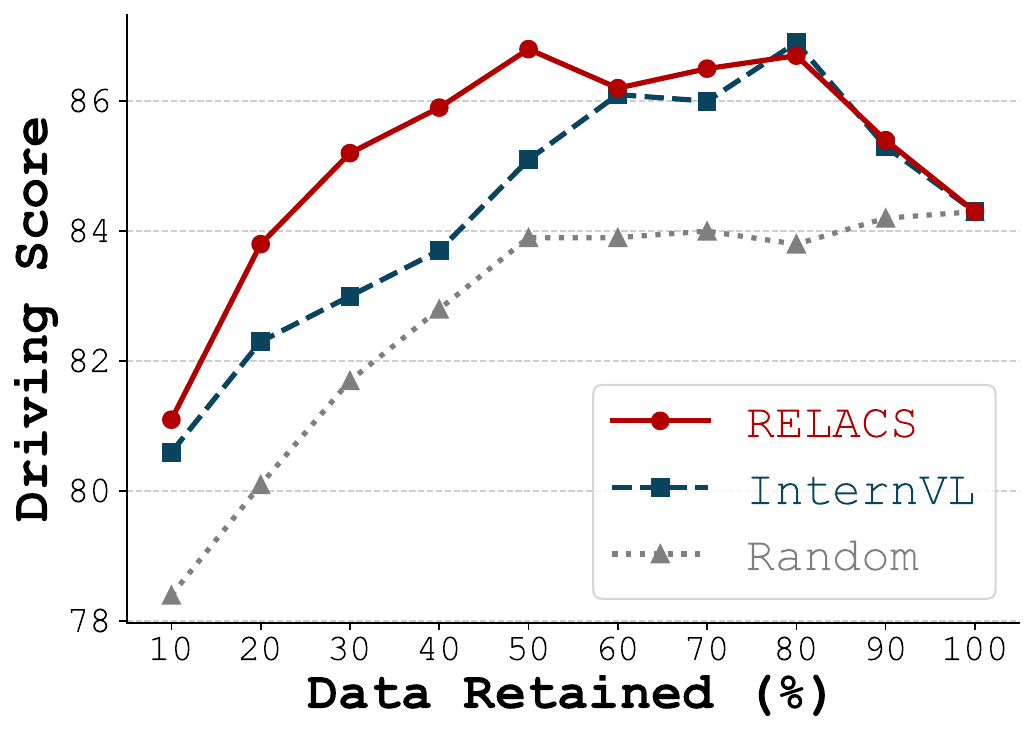}     \caption{BridgeDrive\cite{Liu2026ICLR}}
        \label{fig:filter_b}
    \end{subfigure}
    \hfill
    \begin{subfigure}{0.32\textwidth}
        \centering   \includegraphics[width=\linewidth]{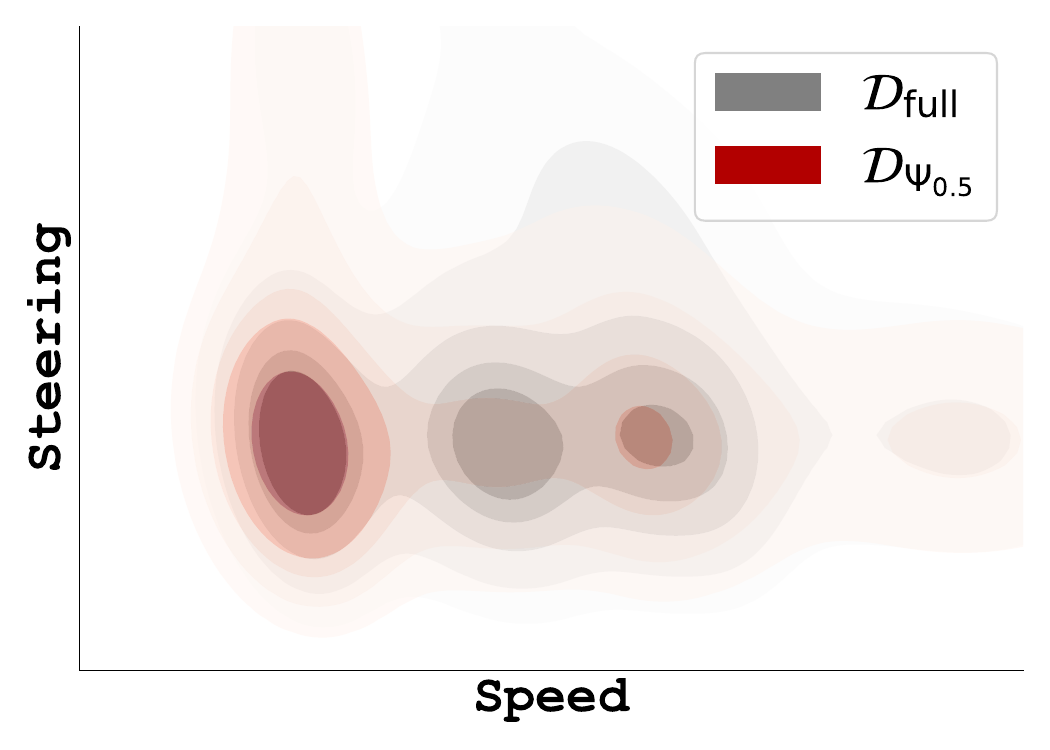} \caption{Filtered \vs Full Data}
        \label{fig:filter_c}
    \end{subfigure}
    
    \caption{\textbf{Reward-Guided Filtering for Behavior Cloning}. We report driving scores of \textbf{(a)} TransFuser++ and \textbf{(b)} BridgeDrive policies trained across varying data retention ratios ($\alpha$) on Bench2Drive\cite{Jia2024NeurIPS}. RELACS-curated subsets outperform both random sampling and InternVL baselines, especially at low data regimes. Crucially, for both policies, the peak performance is achieved using only half of the dataset ($\alpha = 0.5$) curated by RELACS, surpassing the agents trained on the entire dataset ($\alpha=1.0$).        \textbf{(c)} By excluding the more aggressive tail of the demonstrations, RELACS isolates a safer, smoother training distribution $\mathcal{D}_{\Psi_{0.5}}$ that yields more stable and efficient driving.}
    \vspace{-10pt}
    \label{fig:exp3}
\end{figure}

\boldparagraph{Results} \figref{fig:exp3} illustrates the driving scores of the trained agents as a function of the data retention ratio $\alpha$. 
For both policies, RELACS improves data efficiency by achieving peak performance by using only half of the data at 50\%. 
Policies trained on subsets filtered by RELACS outperform InternVL and random filtering in low data regimes, \ie, 10\% to 50\%. 
The performance converges to similar levels in higher data regimes, where RELACS and InternVL perform similarly, and better than random filtering. 
This experiment reveals potential gains in data efficiency by filtering large driving datasets used in behavior cloning.




\boldquestion{What kind of data is filtered?}
Analyzing the kinematic properties of the curated subsets reveals 
insights into how this filtering shapes the training distribution (Fig. \ref{fig:filter_c}). We observe that filtering by RELACS inherently acts as a safety mechanism by isolating more cautious and stable driving demonstrations. Specifically, the top 50\% of the dataset, selected by RELACS, exhibits approximately a 29\% lower mean speed and a 12\% lower steering magnitude than the bottom 50\%. This indicates that RELACS effectively prioritizes smooth, controlled navigation, thereby enabling a filtering mechanism that yields an inherently safer, more consistent data distribution for behavior cloning, directly contributing to the enhanced stability of the resulting policies. 

\subsection{Ablation Studies}
\label{subsec:ablations}

Finally, we investigate the impact of our core design choices on the ranking performance of RELACS. Specifically, we ablate the importance of counterfactuals, the choice of visual encoder, and the length of the horizon in our state value formulation (Eq. \ref{eq:sv}). The results of all three ablations are summarized in \tabref{tab:ablations}. Here, we train all model variants for fewer iterations on a smaller subset.

\boldparagraph{The Necessity of Counterfactual Data} 
Our most critical ablation investigates the foundational hypothesis of our methodology, the necessity of the Counterfactual CARLA (COCA) dataset. We train a variant of RELACS solely on the expert rollouts (no interventions) and compare it against the model trained on the full counterfactual branching structure. As shown in \tabref{tab:ablation_data}, training on expert-only data causes a catastrophic collapse in performance. This validates our earlier claim: without observing a spectrum of behaviors diverging from the same initial state, the reward model cannot learn fine-grained distinctions in driving quality or generalize beyond the expert distribution. It fails to recognize infractions, rendering it essentially blind to suboptimal behavior in the wild.

\begin{table*}[t]
\centering
\caption{\textbf{Ablation Studies.} We evaluate the impact of counterfactuals (COCA), visual encoder, and horizon length on ranking performance. The default configuration used in our main experiments is highlighted in \colorbox{gray!15}{gray}.} 
\label{tab:ablations}

\captionsetup[subtable]{font=footnotesize}

\footnotesize 
\setlength{\tabcolsep}{1pt} 

\begin{subtable}{0.36\linewidth}
\centering
\caption{Training Data}
\label{tab:ablation_data}
\begin{tabular}{@{} l c c @{}}
\toprule
& \textbf{Nexar} & \textbf{MM-AU} \\
\cmidrule(lr){2-2} \cmidrule(l){3-3}
\textbf{Data} & $\Delta r\uparrow$ & $\Delta r\uparrow$ \\
\midrule
Expert-only & 0.21 & 0.21 \\
\rowcolor{gray!15} 
COCA & \textbf{0.39} & \textbf{0.57} \\
\bottomrule
\end{tabular}
\end{subtable}
\hfill
\begin{subtable}{0.36\linewidth}
\centering
\caption{Visual Encoder Type}
\label{tab:ablation_enc}
\begin{tabular}{@{} l c c @{}}
\toprule
& \textbf{Nexar} & \textbf{MM-AU} \\
\cmidrule(lr){2-2} \cmidrule(l){3-3}
\textbf{Encoder} & $\Delta r\uparrow$ & $\Delta r\uparrow$ \\
\midrule
DINOv2 & 0.29 & 0.50 \\
\rowcolor{gray!15} 
Cosmos & \textbf{0.39} & \textbf{0.57} \\
\bottomrule
\end{tabular}
\end{subtable}
\hfill
\begin{subtable}{0.25\linewidth}
\centering
\caption{Horizon ($H$)}
\label{tab:ablation_h}
\begin{tabular}{@{} l c c @{}}
\toprule
& \textbf{Nexar} & \textbf{MM-AU} \\
\cmidrule(lr){2-2} \cmidrule(l){3-3}
\textbf{$H$} & $\Delta r\uparrow$ & $\Delta r\uparrow$ \\
\midrule
1 & 0.29 & 0.44 \\
\rowcolor{gray!15} 
2 & \textbf{0.39} & \textbf{0.57} \\
3 & 0.38 & 0.55 \\
\bottomrule
\end{tabular}
\end{subtable}
\vspace{-10pt}
\end{table*}

\boldparagraph{Temporal Reasoning via Video Encoders}
Next, we ablate the choice of visual representation by replacing the Cosmos video tokenizer~\cite{Nvidia2025Cosmos} with a per-frame image encoder, DINOv2~\cite{Oquab2024TMLR} (implementation details provided in the Appendix). \tabref{tab:ablation_enc} demonstrates that the video encoder outperforms the image-based approach. Furthermore, utilizing a video tokenizer presents a computational advantage during inference. The video encoder requires only 0.07 seconds per segment, whereas per-image DINOv2 encoder nearly doubles the runtime to 0.12 seconds.

\boldparagraph{Tuning the Foresight Horizon}
Finally, we ablate the horizon hyperparameter $H$, which defines how far into the future the State Value (SV) propagates Infraction Penalties (IP). \tabref{tab:ablation_h} illustrates that $H=2$ serves as the optimal temporal window. When the horizon is shorter ($H=1$), the model acts myopically, failing to adequately penalize the early states that lead to later failures. Conversely, extending the horizon ($H=3$) also results in a performance decay since this introduces additional ambiguity and makes the estimation more difficult, as distant future states become less correlated with the current state.

\section{Conclusion and Future Outlook}
\label{sec:conclusion}
We introduced a method to assess driving behavior directly from observations. To overcome the lack of datasets capturing suboptimal behavior, we constructed COCA, a large counterfactual driving dataset with controlled interventions. Using COCA, we trained RELACS as a driving evaluator that predicts a reward signal aligned with driving quality. Despite being trained solely on synthetic data, our model generalizes well across diverse real-world scenarios - both when ranking real-world recordings and evaluating autonomous policies in a closed-loop simulator. Finally, we demonstrated its practical value for data filtering, improving data efficiency, and highlighting its potential for large-scale real-world data curation. 

\boldparagraph{Limitations}
Our model requires full rollouts for scoring and can be affected by rendering artifacts in crash scenarios when physics is imperfect. As rendering quality improves, we expect our method to benefit accordingly. Additionally, since our counterfactual driving data is generated within a simulation environment, it naturally inherits a domain gap. An exciting future direction is to synthesize more realistic counterfactuals directly from real-world driving logs by improving the action controllability of generative world models.
\section*{Acknowledgement}
This project is funded by the European Union (ERC, ENSURE, 101116486) with additional compute support from Leonardo Booster (EuroHPC Joint Undertaking, AIFAC-S07-110). Views and opinions expressed are however those of the author(s) only and do not necessarily reflect those of the European Union or the European Research Council. Neither the European Union nor the granting authority can be held responsible for them. The numerical calculations reported in this paper were partially performed using the EuroHPC Joint Undertaking (EuroHPC JU) supercomputer MareNostrum 5, hosted by the Barcelona Supercomputing Center (BSC). Access to MareNostrum 5 was provided through a national access call coordinated by the Scientific and Technological Research Council of Turkey (TÜBİTAK) The National Academic Network and Information Center (ULAKBIM). We gratefully acknowledge BSC, TÜBİTAK ULAKBİM, and the EuroHPC JU for providing access to these resources and supporting this research. We thank Ahmet Mert Yazıcı and Sertaç Derya for their help with evaluations.

%
%
\bibliographystyle{splncs04}
\bibliography{main}
\end{document}